\documentclass[10pt,twocolumn,letterpaper]{article}

\usepackage[pagenumbers]{cvpr} 

\usepackage{placeins}

\definecolor{cvprblue}{rgb}{0.21,0.49,0.74}
\usepackage[pagebackref,breaklinks,colorlinks,allcolors=cvprblue]{hyperref}

\def\confName{CVPR}
\def\confYear{2027}

\title{GRACE: Generalizable Camera-Agnostic Ray Encoding for 3D Reconstruction}

\author{Jaehun Kim \quad Jungwoon Kang \quad Jongyoo Kim\thanks{Corresponding author.}\\
Department of Electrical and Electronic Engineering, Yonsei University\\
Seoul, Republic of Korea\\
{\tt\small \{dbice, jw.kang, jy.kim\}@yonsei.ac.kr}
}

\begin{document}
\twocolumn[{
\renewcommand\twocolumn[1][]{#1}%
\maketitle
\begin{center}
    \captionsetup{type=figure}
    \includegraphics[width=0.85\textwidth]{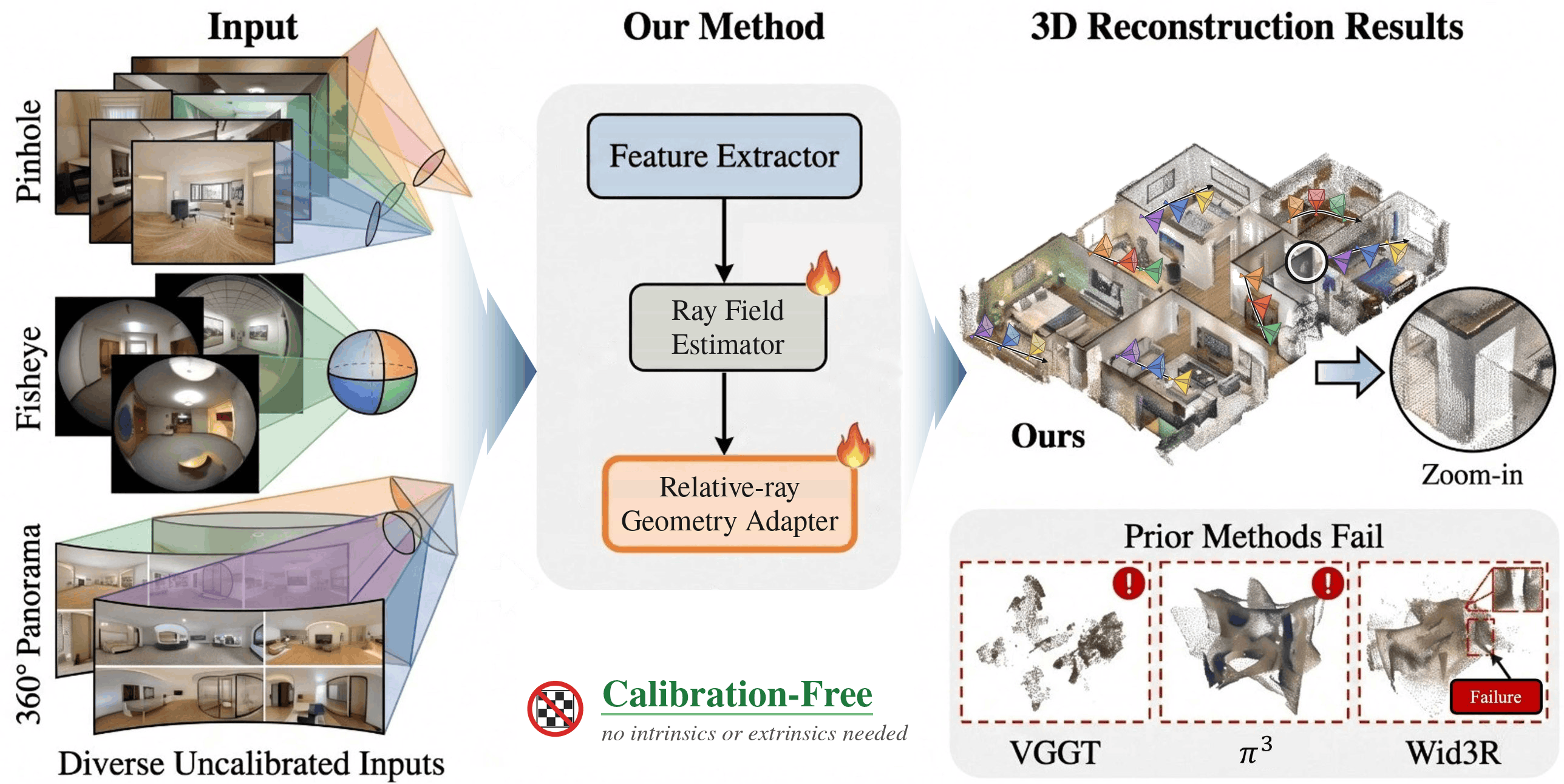}
\caption{\textbf{RGB-only adaptation to diverse camera projections.} Given uncalibrated diverse camera image sets, GRACE infers camera-local rays and injects them into the frozen backbone, requiring no camera parameters at inference. In this example, prior feed-forward models fragment rooms, whereas GRACE recovers a coherent scene.}
\label{fig:teaser}

\end{center}
}]
\begin{abstract}
Feed-forward 3D foundation models pretrained on perspective images rely on image-plane rotary position encoding, yet under fisheye and equirectangular projections, equal pixel offsets map to different viewing directions. In practice, they break scenes and lose consistent camera poses on wide-FoV inputs, which often lack the camera metadata needed to correct them. We present GRACE, an RGB-only framework that adapts a pretrained model to diverse camera projections. GRACE predicts a camera-local ray field from each image, and parallel adapters encode these rays alongside pixel positions in cross-view attention, without camera parameters at inference. Across pinhole, fisheye, and panoramic datasets, GRACE achieves the best results on nearly every metric of 3D reconstruction, depth, and camera pose estimation.
\end{abstract}
\section{Introduction}
\label{sec:intro}

Recovering 3D geometry and camera poses from images underpins applications in AR/VR, robotics, and autonomous driving~\cite{sun2021neuralrecon,campos2021orbslam3,yogamani2019woodscape}, many of which increasingly rely on wide-FoV sensors such as fisheye and $360^\circ$ cameras~\cite{yogamani2019woodscape,zhang2025pansplat,panovggt}. Recent feed-forward models recover geometry and poses directly from image collections~\cite{dust3r,mast3r,vggt,pi3}, but being trained predominantly on perspective imagery, they often produce fragmented surfaces and inconsistent scene layouts on fisheye or panoramic inputs (\cref{fig:teaser}). Since Internet imagery and multi-device collections often lack usable camera metadata, adapting these models to diverse lenses from RGB alone is essential in practice.

Feed-forward geometry transformers such as VGGT and $\pi^3$ index patch tokens with image-plane 2D rotary positional embeddings (RoPE) throughout aggregation~\cite{roformer,vggt,pi3}. Under different projections, however, identical grid offsets span different angular separations, failing to encode projection-consistent geometry. While camera-aware encodings inject frustums or ray angles into attention~\cite{prope,wu2026rayrope,gray}, adapting perspective-pretrained models without metadata raises a key question: \emph{How can image-inferred rays condition multi-view interactions while preserving the backbone's native aggregation pathway?}

Existing approaches fall short of answering this question. PRoPE and RayRoPE assume posed cameras, while G-ray still depends on calibrated or externally estimated ray maps~\cite{prope,wu2026rayrope,gray}. Although RGB-based calibration can infer camera rays~\cite{tiradogarin2025anycalib}, how to couple them with a frozen reconstruction backbone remains underexplored, as overwriting native grid-based phases risks disrupting perspective-pretrained positional representations. The challenge is thus to inject inferred rays as complementary geometric cues without replacing the native aggregation pathway.

To this end, we propose GRACE, an RGB-only framework built on a frozen $\pi^3$ backbone~\cite{pi3} that addresses each part of this challenge. Because no camera parameters are available, a Ray Field Estimator (RFE) infers a continuous camera-local ray field from each image. To let attention account for viewing direction without discarding the grid cue that the backbone relies on, a hybrid rotary operator rotates features by both pixel coordinates and predicted direction cosines. To preserve the native aggregation pathway, this operator acts only inside Relative Ray Geometry Adapters (RRGAs), attached in parallel to every other global block, which add geometry as zero-initialized residual corrections without altering pretrained aggregator weights.

Our contributions are threefold:
\begin{itemize}
    \item \textbf{Calibration-free ray-conditioned aggregation.} We target the mismatch between image-plane positional encoding and viewing geometry in perspective-pretrained reconstruction models on wide-FoV inputs, and address it from RGB alone by conditioning cross-view attention on image-inferred camera-local rays.
    \item \textbf{Ray conditioning that preserves pretrained priors.} A hybrid pixel--ray rotary operator, injected through zero-initialized parallel adapters, adds directional geometry while leaving the native pathway intact, outperforming LoRA under a matched budget and a 2D RoPE adapter.
    \item \textbf{Strong results across projections.} GRACE outperforms the evaluated feed-forward baselines on nearly every reconstruction, depth, and pose metric across five test groups, including the unseen Stanford2D3D dataset.
\end{itemize}
\section{Related Work}
\label{sec:related}

\paragraph{Feed-forward 3D reconstruction.}
Feed-forward methods replace iterative optimization with learned geometric inference. DUSt3R regresses dense point maps from image pairs, and MASt3R improves geometric matching~\cite{dust3r,mast3r}, while MUSt3R extends reconstruction to multiple views via a memory mechanism~\cite{must3r}. VGGT jointly predicts geometry and camera poses through alternating frame-wise and global attention, and VGGT-$\Omega$ improves scalability with streamlined heads~\cite{vggt,vggtomega}. $\pi^3$ removes the designated reference view through permutation-equivariant aggregation, while MapAnything supports optional geometric inputs~\cite{pi3,mapanything}. Trained predominantly on perspective imagery, these models ignore projection-dependent ray mappings. GRACE adapts $\pi^3$ to diverse cameras without retraining backbone.

\paragraph{Efficient aggregation and geometric positional encoding.}
The cost of global attention has motivated various compression strategies for VGGT-style models~\cite{shen2026fastvggt,wang2026httm,avggt,elflein2026vggt3}; notably, the layerwise analysis of AVGGT informs our adapter placement. In parallel, positional encodings dictate how attention represents geometry. 2D RoPE encodes patch-grid positions~\cite{roformer,vggt,pi3}. GTA extends rotary actions to values via camera transformations~\cite{miyato2024gta}, PRoPE and RayRoPE incorporate camera frustums or projective rays~\cite{prope,wu2026rayrope}, and G-ray parameterizes rotary phases using calibrated or externally estimated ray maps~\cite{gray}. Spherical RoPE and camera-conditioned adapters have also been explored for generation~\cite{spherope,ucpe}. GRACE instead targets the uncalibrated setting, using parallel adapters that combine pixel coordinates with RGB-predicted camera-local rays to capture lens projection rather than inter-camera transformations.

\paragraph{Wide-FoV and non-perspective 3D reconstruction.}
Fisheye and panoramic imagery introduce projection-dependent ray mappings that challenge perspective-trained models. For monocular geometry, UniK3D, Depth Any Camera, and OmniPoint generalize depth or ray estimation across camera models~\cite{unik3d,guo2025dac,ye2026omnipoint}, while Distortion Extenders (DEX) adapt perspective features to fisheye inputs~\cite{gangopadhyay2026dex}. For multi-view reconstruction, Fisheye3R, VGGT-360, PanoVGGT, and Argus target fisheye or panoramic geometry and pose recovery~\cite{fisheye3r,Yuan_2026_CVPR,panovggt,li2026argus}. Wid3R pairs spherical-harmonic rays with camera-model tokens, whereas CAM3R estimates rays and pairwise geometry prior to global alignment~\cite{jung2026wid3r,guruprasad2026cam3r}. X-Lens addresses calibrated mixed fisheye--pinhole depth estimation using camera-conditioning tokens and Jacobian-based distortion-aware cross-attention ~\cite{zhou2026xlens}. Unlike these approaches, GRACE jointly recovers multi-view geometry and pose within a single frozen $\pi^3$ backbone, conditioning parallel adapters on RGB-predicted rays without camera-model tokens or pairwise alignment.
\section{Method}
\label{sec:method}
\begin{figure*}[t]
\centering
\includegraphics[width=0.90\textwidth]{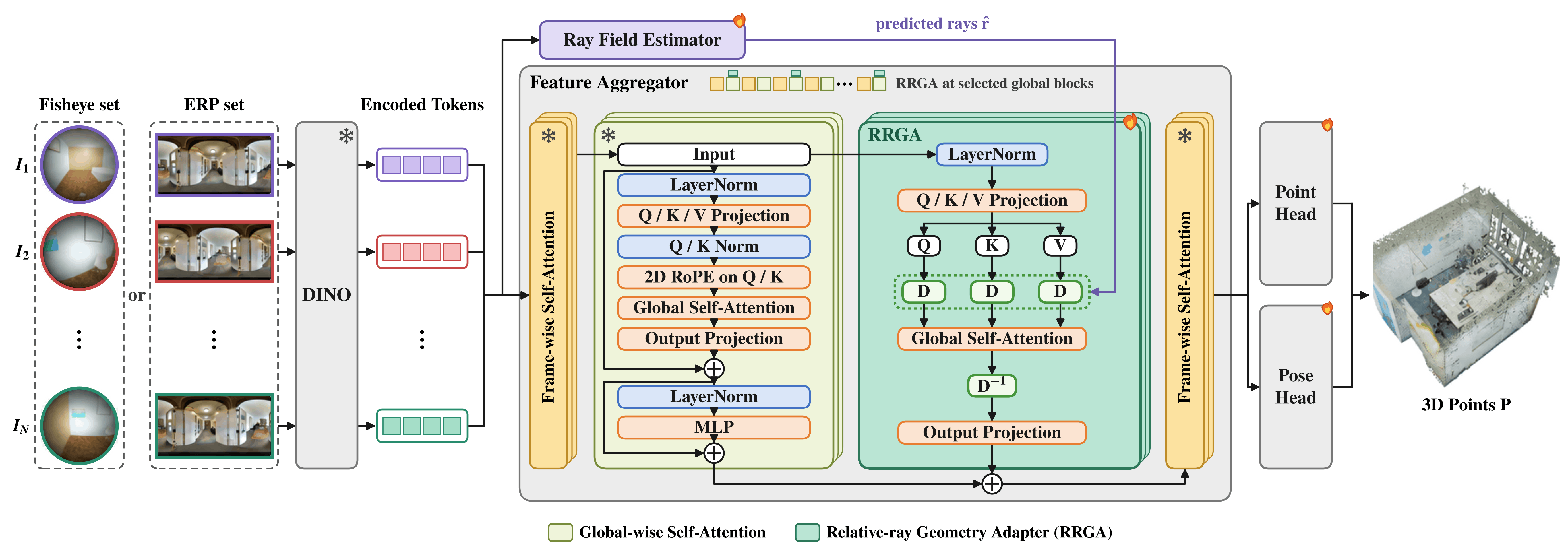}
\caption{\textbf{GRACE pipeline.} Uncalibrated pinhole, or fisheye, or panoramic images pass through the frozen DINO encoder and $\pi^3$ aggregator, as in the original model. In parallel, the RFE infers the viewing direction of each patch from the same features, and RRGAs inject this ray geometry into every other global block, so that the frozen aggregation is conditioned on viewing direction as well as image position. The point and pose heads then decode a consistent 3D reconstruction. Flame and snowflake icons mark trainable (RFE, RRGAs, heads) and frozen modules.}
\label{fig:pipeline}
\end{figure*}

\paragraph{Overview.}
GRACE (\cref{fig:pipeline}) corrects the positional cues of a perspective-pretrained aggregator for wide-FoV inputs without calibration: it infers each token's viewing direction from RGB (\cref{sec:rfe}), encodes it alongside pixel position in attention (\cref{sec:operator}), and injects this encoding through parallel adapters that preserve the pretrained pathway (\cref{sec:adaptation}).

\subsection{Preliminaries}
\label{sec:problem}
\paragraph{Notation.}
Given $N$ RGB images $I_i\in\mathbb R^{3\times H\times W}$ captured by cameras with diverse projections, GRACE predicts
\begin{equation}
f(\{I_i\}_{i=1}^{N})=\{\hat T_i,\hat X_i,\hat\rho_i\}_{i=1}^{N},
\quad \hat\rho_i(\mathbf u)=\|\hat X_i(\mathbf u)\|_2,
\label{eq:formulation}
\end{equation}
where $\hat{(\cdot)}$ and $(\cdot)^{*}$ denote predictions and ground truth, and $\mathbf u=(u,v)\in[0,1]^2$ is a normalized image coordinate. Here $\hat X_i\in\mathbb R^{3\times H\times W}$ is a camera-local point map, $\hat\rho_i$ its radial distance, and $\hat T_i=(\hat R_i,\hat{\mathbf t}_i)\in\mathrm{SE}(3)$ a camera-to-world pose with rotation $\hat R_i$ and translation $\hat{\mathbf t}_i$, defined up to a global rigid transform. Token $a=(i,p)$ denotes patch $p$ of image $i$, with grid position $\mathbf g_a$.

\paragraph{Grid-offset encoding under wide FoV.}
Let $\mathcal R(\alpha)=\bigl(\begin{smallmatrix}\cos\alpha&-\sin\alpha\\\sin\alpha&\cos\alpha\end{smallmatrix}\bigr)$ rotate a pair of feature channels. RoPE assigns token $a$ a block-diagonal rotation $\Gamma_a$ whose angles are proportional to $\mathbf g_a$. Since $\mathcal R(\alpha)^\top\mathcal R(\alpha')=\mathcal R(\alpha'-\alpha)$~\cite{roformer}, the attention score between a query $q_a$ and a key $k_b$, $q_a^\top\Gamma_a^\top\Gamma_bk_b$, depends only on the grid offset $\mathbf g_b-\mathbf g_a$. VGGT-style models apply this encoding in every attention block~\cite{vggt,pi3}, so their multi-view priors are learned on grid offsets, which track angular separation closely under perspective cameras. This correspondence breaks under wide-FoV projection. In an equirectangular image, patches on the left and right borders observe adjacent directions yet lie at the largest grid offset, and near the poles a fixed horizontal offset spans an angle that shrinks with latitude; in a fisheye image, the angle subtended by an offset changes with radial distance in a lens-dependent way. The aggregator therefore treats patches with similar viewing directions as distant and vice versa, and no fixed function of the grid offset can correct this, because the mapping depends on the unknown projection of each camera.

\subsection{Inferring Viewing Directions without Calibration}
\label{sec:rfe}
Correcting these cues requires the viewing direction of each token, the unit ray $\mathbf r\in\mathbb S^2$ along which its patch is observed in the camera frame. Without calibration, this direction must be inferred from image content, and a single predictor must cover pinhole, fisheye, and panoramic projections whose image-to-ray mappings differ in form. We therefore predict, for each image, a continuous ray field that is defined at every image coordinate and expresses all three projection types with a few parameters.

\paragraph{Continuous ray field.}
A query $\mathbf u$ is first mapped to an intermediate spherical chart $\mathbf s_i(\mathbf u)\in\mathbb S^2$ with chart parameters $\boldsymbol\xi_i=(h_{x,i},u_{0,i},v_{0,i})$. With $h_{y,i}=h_{x,i}H/W$,
\begin{equation}
\begin{aligned}
\lambda_i&=(u-u_{0,i})h_{x,i},\quad
\varphi_i=(v-v_{0,i})h_{y,i},\\
\mathbf s_i(\mathbf u)&=(\cos\varphi_i\sin\lambda_i,-\sin\varphi_i,
                         \cos\varphi_i\cos\lambda_i)^\top,
\end{aligned}
\label{eq:chart}
\end{equation}
where $h_{x,i}\in(0,2\pi)$ sets the horizontal span of $\mathbf s_i$ and $(u_{0,i},v_{0,i})\in(0,1)^2$ locates the image point mapped to $(0,0,1)^\top$. Coefficients $C_i\in\mathbb R^{15\times3}$ of the real spherical-harmonic (SH) basis $Y_{1:3}(\mathbf s)=[Y_\ell^m(\mathbf s)]_{1\le\ell\le3,\,|m|\le\ell}\in\mathbb R^{15}$, which excludes the constant term, then deform the chart into the ray field
\begin{equation}
\mathbf r_i(\mathbf u)=\operatorname{normalize}
\left[C_i^\top Y_{1:3}(\mathbf s_i(\mathbf u))\right].
\label{eq:rayfield}
\end{equation}

\paragraph{Prediction from frozen features.}
Prior work has inferred ray-based camera representations from image features~\cite{zhang2024raydiffusion}. RFE instead predicts camera-local viewing directions to condition multi-view aggregation. It reads frozen DINOv2 patch features $F_i\in\mathbb R^{P\times1024}$~\cite{dinov2}, with $P=(H/14)(W/14)$ patches, and uses a Transformer encoder to predict $\hat{\boldsymbol\xi}_i$ and $\hat C_i$ without camera labels or intrinsics at inference. Evaluating the resulting field $\hat{\mathbf r}_i$ (\cref{eq:chart,eq:rayfield}) at patch centers $\mathbf u_p$ yields unit rays $\hat{\mathbf r}_a=\hat{\mathbf r}_i(\mathbf u_p)$ shared by all adapters. Unlike UniK3D~\cite{unik3d}, which predicts this field for monocular 3D estimation, RFE is jointly trained with reconstruction: direct ray supervision (\cref{eq:rfeloss}) anchors the field to camera geometry, while reconstruction gradients through the adapters provide task-specific feedback.

\subsection{Encoding Viewing Directions in Attention}
\label{sec:operator}
Attention should compare tokens by viewing direction while keeping the grid cue that the aggregator relies on, with ray phases that remain well behaved at poles and panorama seams. We therefore use a hybrid rotary operator driven by both pixel coordinates and the direction cosines $\hat r_{a,c}=\hat{\mathbf r}_a^\top\mathbf e_c$, the components of $\hat{\mathbf r}_a$ along the camera axes $\mathbf e_c$, $c\in\{x,y,z\}$.

\begin{figure}[t]
\centering
\includegraphics[width=.50\columnwidth]{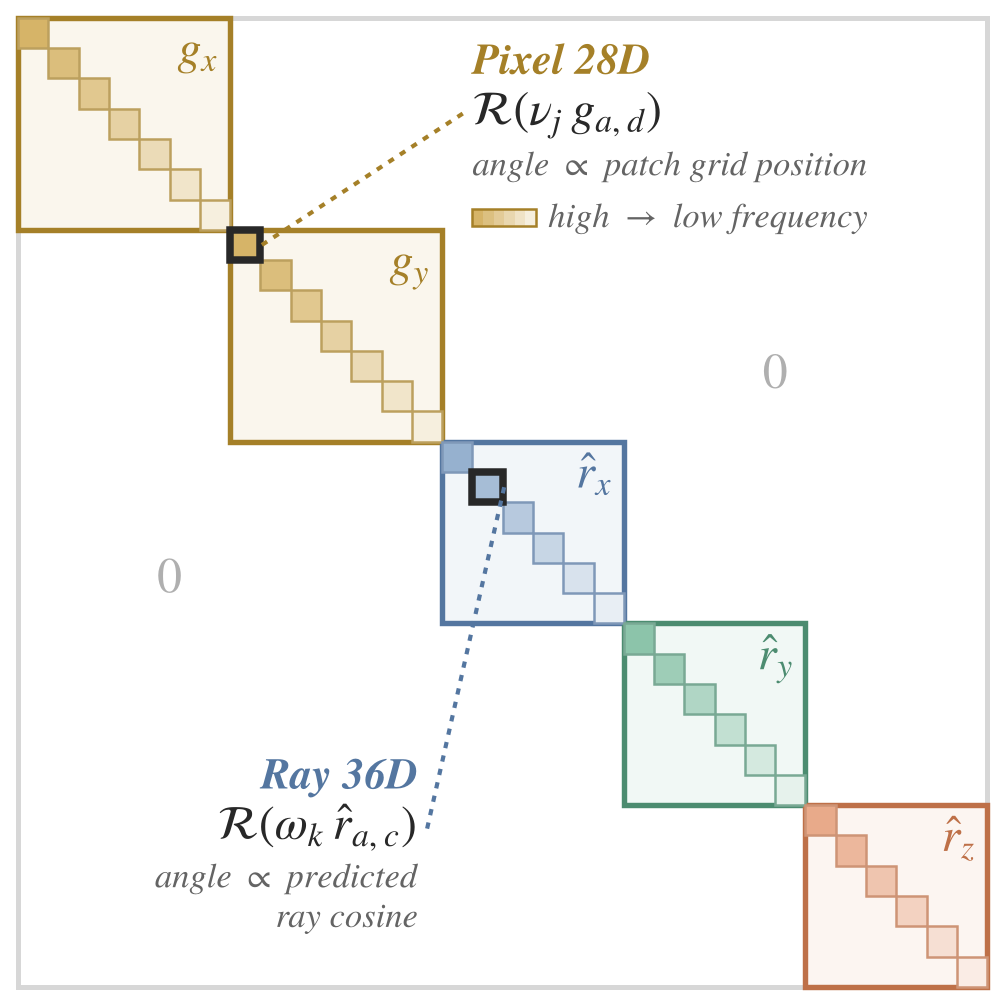}
\caption{\textbf{Hybrid pixel--ray rotary operator.} Each RRGA head applies a block-diagonal operator $D_a$: 28D for patch-grid coordinates and 36D for predicted direction cosines. Shading runs from high to low frequency within each coordinate.}
\label{fig:rope}
\end{figure}

\paragraph{Hybrid pixel--ray operator.}
Within each 64D adapter head, feature-channel pairs are rotated by both the patch position and the viewing direction of token $a$ (\cref{fig:rope}):
\begin{equation}
\begin{gathered}
D_{\mathrm{pixel},a}=\bigoplus\nolimits_{d,j}\mathcal R(\nu_jg_{a,d}),\quad
D_{\mathrm{ray},a}=\bigoplus\nolimits_{c,k}\mathcal R(\omega_k\hat r_{a,c}),\\
D_a=D_{\mathrm{pixel},a}\oplus D_{\mathrm{ray},a}.
\end{gathered}
\label{eq:operator}
\end{equation}
The pixel block rotates 28 channels by the one-based patch indices $\mathbf g_a=(\mathrm{col}_a+1,\mathrm{row}_a+1)$ along axes $d\in\{x,y\}$ with frequencies $\nu_j=100^{-j/8}$ ($j=0,\dots,6$), and the ray block rotates 36 channels by $\hat r_{a,c}$ with $\omega_k=100^{-k/6}$ ($k=0,\dots,5$). Block-diagonal stacking ($\bigoplus$) assembles these 32 rotations into $D_a\in\mathbb R^{64\times64}$, ordered from high to low frequency per coordinate.

\paragraph{Relative pixel--ray operator.}
Because the rotations act block-wise, the relative operator between tokens $a$ and $b$ separates into a pixel part and a ray part:
\begin{equation}
D_a^\top D_b=\bigoplus\nolimits_{d,j}\mathcal R\big(\nu_j[g_{b,d}-g_{a,d}]\big)\oplus\bigoplus\nolimits_{c,k}\mathcal R\big(\omega_k[\hat r_{b,c}-\hat r_{a,c}]\big).
\label{eq:relative}
\end{equation}
The pixel part retains the raster offset of image-plane RoPE, while the ray part adds the difference between predicted viewing directions, the quantity that wide-FoV projections distort. With $U_{ab}=D_a^\top D_b$ and projected features $q_a,k_b,v_b\in\mathbb R^{64}$, each adapter computes
\begin{equation}
w_{ab}=\operatorname{softmax}_b\!\left(\frac{q_a^\top U_{ab}k_b}{\sqrt{64}}\right),
\qquad o_a=\sum_b w_{ab}U_{ab}v_b,
\label{eq:attention}
\end{equation}
so the directional difference shapes both which tokens are attended and how their values are expressed relative to the query. Rotating queries, keys, and values by their own operators and the aggregated output by $D_a^\top$ realizes \cref{eq:attention} without forming pairwise operators~\cite{miyato2024gta}. Since the rays of each view are expressed in its own camera frame, the ray part acts as a projection-aware positional code rather than encoding relative camera poses, which the frozen aggregator continues to infer.

\paragraph{Why direction cosines.}
Representing rays by angles would introduce singularities. Recovering the azimuth of a unit ray $\mathbf r=(r_x,r_y,r_z)^\top$ as $\lambda=\operatorname{atan2}(r_x,r_z)$ gives, away from the poles and the branch cut,
\begin{equation}
\mathrm d\lambda=\frac{r_z\,\mathrm dr_x-r_x\,\mathrm dr_z}{r_x^2+r_z^2},\qquad
\|\nabla_{\mathbb S^2}\lambda\|_2=\frac{1}{\sqrt{r_x^2+r_z^2}}.
\label{eq:azimuth}
\end{equation}
Near the poles, a small change in direction can thus produce a large change in azimuth, and across the longitude seam the azimuth jumps by $2\pi$, so using azimuth and elevation as linear rotary coordinates inherits both singularities. The ray phases of GRACE, $\alpha_{c,k}=\omega_k\hat r_{a,c}$, instead satisfy $\mathrm d\alpha_{c,k}=\omega_k\,\mathrm d\hat r_{a,c}$, so the map from a unit ray to its phases involves no inverse trigonometric function or singular denominator.

Each rotation block satisfies $\|\mathcal R'(\alpha)\|_F^2=2$, and all three ray components share the frequencies $\omega_k$. Substituting $\mathrm d\hat{\mathbf r}_i=J_i\,\mathrm d\mathbf u$ with the field Jacobian $J_i=\partial\hat{\mathbf r}_i/\partial\mathbf u$ gives
\begin{equation}
\begin{aligned}
\|\mathrm dD_{\mathrm{ray}}\|_F^2
&=2\sum_{c,k}\omega_k^2(\mathrm d\hat r_{i,c})^2\\
&=2\Omega^2\,\mathrm d\mathbf u^\top J_i^\top J_i\,\mathrm d\mathbf u,
\end{aligned}
\label{eq:metric}
\end{equation}
where $\Omega^2=\sum_k\omega_k^2$. For the same image displacement, the ray operator therefore changes more where the predicted viewing direction changes more, exactly where grid-based phases are least faithful. On $\mathbf s_i$, $\|\mathrm d\mathbf s_i\|_2^2=\cos^2\varphi_i\,\mathrm d\lambda_i^2+\mathrm d\varphi_i^2$ reflects the shrinking longitudinal change toward the poles~\cite{spherope}, while the local metric of $\hat{\mathbf r}_i$, including the SH deformation, is given by $J_i^\top J_i$.

For finite ray errors, applying $\|\mathcal R(\alpha)-\mathcal R(\alpha')\|_F^2=8\sin^2\!\big((\alpha-\alpha')/2\big)\le2(\alpha-\alpha')^2$ to each block yields
\begin{equation}
\|D_{\mathrm{ray}}(\mathbf r)-D_{\mathrm{ray}}(\mathbf r')\|_F\le\sqrt2\,\Omega\,\|\mathbf r-\mathbf r'\|_2,
\label{eq:bound}
\end{equation}
so a ray prediction error perturbs the operator at most proportionally for fixed features. Since each $D_a$ is orthogonal, $\|D_a\mathbf x\|_2=\|\mathbf x\|_2$ and $|q_a^\top D_a^\top D_bk_b|\le\|q_a\|_2\|k_b\|_2$.

\subsection{Preserving the Pretrained Aggregation}
\label{sec:adaptation}
Replacing native RoPE or tuning native attention risks disturbing perspective priors, so we add the operator through parallel adapters as a residual correction.

\paragraph{Parallel residual adapters.}
For native global block $l$ with input $Z_l$, GRACE uses
\begin{equation}
Z_l^{\mathrm{out}}=B_l(Z_l)+W_{o,l}\operatorname{RRGA}_l(Z_l,\{\hat{\mathbf r}_a\},\{\mathbf g_a\}),
\label{eq:residual}
\end{equation}
where $B_l$ is the frozen block, so the adapter output is added after the native block and is processed only by subsequent layers. $\operatorname{RRGA}_l$ computes \cref{eq:attention} across views, and $W_{o,l}$ projects its output to the backbone width. Zero-initialized conditioning pathways have been used to adapt pretrained models~\cite{zhang2023controlnet}. Accordingly, we initialize $W_{o,l}$ to zero, so the adapter contributes no residual at initialization while leaving the native aggregation pathway unchanged. We insert RRGAs at every other global block (nine in total), allowing learned geometric cues to propagate through subsequent frozen layers. We analyze this placement in \cref{sec:placement}.

\paragraph{Training objectives.}
Our objective combines dense point-map regression and relative camera-pose supervision, as commonly used in feed-forward reconstruction~\cite{dust3r,vggt,pi3}, with shared-frame geometric supervision and direct ray regression. To address scene-scale ambiguity, we normalize GT points and relative translations by the median GT radial distance $\sigma$ of each scene: $\bar X_i^*=X_i^*/\sigma$ and $\bar{\mathbf t}_{ii'}^*=\mathbf t_{ii'}^*/\sigma$. The network predicts directly at this normalized scale. We adopt the Huber penalty~\cite{huber1964robust} $\psi_\tau$ on the Euclidean norm of each residual, with threshold $\tau=0.1$. Let $\langle\cdot\rangle_{\mathcal M_i}$ denote averaging over valid pixels $\mathcal M_i$ of view $i$. Local geometry is supervised by
\begin{equation}
\mathcal L_{\mathrm{local}}=\frac1N\sum_i
\left\langle
\psi_\tau(\hat X_i-\bar X_i^*)
\right\rangle_{\mathcal M_i}.
\label{eq:local}
\end{equation}

Following the reference-free relative-pose supervision setting of $\pi^3$~\cite{pi3}, we consider ordered view pairs $i\neq i'$. Let $T_{ii'}=T_i^{-1}T_{i'}$ map camera $i'$ to camera $i$, and let $\theta_{ii'}$ denote the geodesic angle between $\hat R_{ii'}$ and $R_{ii'}^*$. We supervise rotation using $1-\cos\theta_{ii'}$ and translation using the Huber penalty:
\begin{equation}
\mathcal L_{\mathrm{pose}}
=\frac{1}{N(N-1)}\sum_{i\ne i'}
\left[
1-\cos\theta_{ii'}
+\psi_\tau(
\hat{\mathbf t}_{ii'}-\bar{\mathbf t}_{ii'}^*
)
\right].
\label{eq:pose}
\end{equation}

To couple geometry and pose in a shared coordinate frame, a central objective in multi-view scene reconstruction~\cite{wang2025cut3r}, we transform predicted points into each reference camera frame. With $\hat X_{i'\to i} =\hat R_{ii'}\hat X_{i'} +\hat{\mathbf t}_{ii'}$ and its GT counterpart $\bar X_{i'\to i}^*$, we supervise the transformed points by
\begin{equation}
\mathcal L_{\mathrm{world}}
=\frac1{N^2}\sum_{i,i'}
\left\langle
\psi_\tau(
\hat X_{i'\to i}-\bar X_{i'\to i}^*
)
\right\rangle_{\mathcal M_{i'}}.
\label{eq:world}
\end{equation}

Motivated by prior methods~\cite{tiradogarin2025anycalib,zhang2025semantic}, RFE is supervised using GT unit directions $\mathbf r_a^*$ at valid patch centers $\mathcal V_i$:
\begin{equation}
\mathcal L_{\mathrm{ray}}
=\frac1N\sum_i\frac1{|\mathcal V_i|}
\sum_{p\in\mathcal V_i}
\|\hat{\mathbf r}_{(i,p)}
-\mathbf r_{(i,p)}^*\|_2^2.
\label{eq:rfeloss}
\end{equation}

The total objective is
\begin{equation}
\mathcal L=\mathcal L_{\mathrm{local}}
+\eta_{\mathrm{pose}}\mathcal L_{\mathrm{pose}}
+\eta_{\mathrm{world}}\mathcal L_{\mathrm{world}}
+\eta_{\mathrm{ray}}\mathcal L_{\mathrm{ray}},
\label{eq:loss}
\end{equation}
where $\eta_{\mathrm{pose}}=\eta_{\mathrm{world}}=1.5$ and $\eta_{\mathrm{ray}}=0.5$.
\section{Experiments}
\label{sec:exp}
\begin{table*}[t]
\centering
\caption{\textbf{3D reconstruction quality.} Accuracy (Acc, m), completeness (Cmp, m), and normal consistency (NC) on test scenes (ScanNet++: fisheye; Stanford2D3D: ERP). Bold and underline denote best and second best; Realsee Syn.\ denotes Realsee Synthetic.}
\label{tab:baseline-recon}
\begingroup
\small
\setlength{\tabcolsep}{1.5pt}
\begin{tabular*}{\textwidth}{@{\extracolsep{\fill}}lccccccccccccccc@{}}
\toprule
 & \multicolumn{3}{c}{\textbf{ScanNet++}} & \multicolumn{3}{c}{\textbf{ASE}} & \multicolumn{3}{c}{\textbf{Realsee Syn.}} & \multicolumn{3}{c}{\textbf{Realsee Real}} & \multicolumn{3}{c}{\textbf{Stanford2D3D}} \\
\cmidrule(lr){2-4}
\cmidrule(lr){5-7}
\cmidrule(lr){8-10}
\cmidrule(lr){11-13}
\cmidrule(lr){14-16}
\textbf{Method} & Acc$\downarrow$ & Cmp$\downarrow$ & NC$\uparrow$ & Acc$\downarrow$ & Cmp$\downarrow$ & NC$\uparrow$ & Acc$\downarrow$ & Cmp$\downarrow$ & NC$\uparrow$ & Acc$\downarrow$ & Cmp$\downarrow$ & NC$\uparrow$ & Acc$\downarrow$ & Cmp$\downarrow$ & NC$\uparrow$ \\
\midrule
$\pi^3$ & 0.091 & 0.073 & 0.783 & 0.393 & 0.617 & 0.718 & 0.451 & 0.856 & \underline{0.558} & 0.446 & 1.370 & 0.533 & 0.532 & 2.181 & 0.575 \\
$\pi^{3*}$ & 0.153 & 0.068 & 0.687 & 0.465 & 0.505 & 0.630 & \underline{0.369} & \underline{0.156} & 0.530 & 0.348 & 0.622 & 0.554 & 0.499 & 0.903 & 0.544 \\
VGGT & 0.138 & 0.096 & 0.730 & 0.590 & 2.251 & 0.519 & 0.456 & 1.329 & 0.548 & 0.462 & 1.863 & 0.532 & 0.519 & 2.550 & 0.526 \\
Wid3R & \underline{0.085} & \underline{0.046} & \underline{0.817} & \underline{0.286} & \underline{0.322} & \underline{0.785} & 0.427 & 0.369 & \underline{0.558} & \underline{0.157} & \underline{0.185} & \underline{0.780} & \underline{0.369} & \underline{0.284} & \underline{0.746} \\
\midrule
Ours & \textbf{0.035} & \textbf{0.031} & \textbf{0.824} & \textbf{0.235} & \textbf{0.249} & \textbf{0.798} & \textbf{0.036} & \textbf{0.029} & \textbf{0.895} & \textbf{0.075} & \textbf{0.078} & \textbf{0.871} & \textbf{0.328} & \textbf{0.216} & \textbf{0.784} \\
\bottomrule
\end{tabular*}
\endgroup
\end{table*}
\begin{table*}[t]
\centering
\caption{\textbf{Depth accuracy.} Absolute relative error (Abs), RMSE (m), and $\delta_1$ ($<1.25$) of radial depth after per-scene median scaling, on the same groups as \cref{tab:baseline-recon}.}
\label{tab:baseline-depth}
\begingroup
\small
\setlength{\tabcolsep}{1.5pt}
\begin{tabular*}{\textwidth}{@{\extracolsep{\fill}}lccccccccccccccc@{}}
\toprule
 & \multicolumn{3}{c}{\textbf{ScanNet++}} & \multicolumn{3}{c}{\textbf{ASE}} & \multicolumn{3}{c}{\textbf{Realsee Syn.}} & \multicolumn{3}{c}{\textbf{Realsee Real}} & \multicolumn{3}{c}{\textbf{Stanford2D3D}} \\
\cmidrule(lr){2-4}
\cmidrule(lr){5-7}
\cmidrule(lr){8-10}
\cmidrule(lr){11-13}
\cmidrule(lr){14-16}
\textbf{Method} & Abs$\downarrow$ & RMSE$\downarrow$ & $\delta_1\uparrow$ & Abs$\downarrow$ & RMSE$\downarrow$ & $\delta_1\uparrow$ & Abs$\downarrow$ & RMSE$\downarrow$ & $\delta_1\uparrow$ & Abs$\downarrow$ & RMSE$\downarrow$ & $\delta_1\uparrow$ & Abs$\downarrow$ & RMSE$\downarrow$ & $\delta_1\uparrow$ \\
\midrule
$\pi^3$ & 0.089 & \underline{0.231} & 0.966 & 0.103 & 0.426 & 0.937 & 0.270 & 0.505 & 0.585 & 0.405 & 1.177 & 0.402 & 0.274 & 1.101 & 0.586 \\
$\pi^{3*}$ & 0.096 & 0.242 & 0.953 & 0.078 & 0.318 & 0.952 & 0.301 & 0.710 & 0.490 & 0.264 & 0.931 & 0.560 & 0.274 & 0.977 & 0.560 \\
VGGT & 0.144 & 0.357 & 0.842 & 0.579 & 1.698 & 0.299 & 0.480 & 0.919 & 0.355 & 0.563 & 1.433 & 0.290 & 0.374 & 1.475 & 0.470 \\
Wid3R & \underline{0.066} & 0.274 & \underline{0.973} & \underline{0.045} & \underline{0.218} & \underline{0.977} & \underline{0.071} & \underline{0.350} & \underline{0.957} & \underline{0.102} & \underline{0.768} & \underline{0.911} & \underline{0.103} & \underline{0.633} & \textbf{0.924} \\
\midrule
Ours & \textbf{0.053} & \textbf{0.163} & \textbf{0.976} & \textbf{0.040} & \textbf{0.195} & \textbf{0.977} & \textbf{0.031} & \textbf{0.179} & \textbf{0.987} & \textbf{0.056} & \textbf{0.475} & \textbf{0.963} & \textbf{0.102} & \textbf{0.528} & \underline{0.921} \\
\bottomrule
\end{tabular*}
\endgroup
\end{table*}
\begin{table*}[t]
\centering
\caption{\textbf{Camera pose accuracy.} Relative rotation accuracy (RRA), relative translation accuracy (RTA), and AUC at a $5^\circ$ threshold (\cref{sec:setup}, in \%) on the same test groups as \cref{tab:baseline-recon}. All views within each Realsee Synthetic scene share the same GT orientation, so its RRA measures rotational consistency across views rather than the recovery of diverse relative rotations; we do not use it as evidence of relative rotation estimation.}
\label{tab:baseline-pose}
\begingroup
\small
\setlength{\tabcolsep}{1.5pt}
\begin{tabular*}{\textwidth}{@{\extracolsep{\fill}}lccccccccccccccc@{}}
\toprule
 & \multicolumn{3}{c}{\textbf{ScanNet++}} & \multicolumn{3}{c}{\textbf{ASE}} & \multicolumn{3}{c}{\textbf{Realsee Syn.}} & \multicolumn{3}{c}{\textbf{Realsee Real}} & \multicolumn{3}{c}{\textbf{Stanford2D3D}} \\
\cmidrule(lr){2-4}
\cmidrule(lr){5-7}
\cmidrule(lr){8-10}
\cmidrule(lr){11-13}
\cmidrule(lr){14-16}
\textbf{Method} & RRA$\uparrow$ & RTA$\uparrow$ & AUC$\uparrow$ & RRA$\uparrow$ & RTA$\uparrow$ & AUC$\uparrow$ & RRA$\uparrow$ & RTA$\uparrow$ & AUC$\uparrow$ & RRA$\uparrow$ & RTA$\uparrow$ & AUC$\uparrow$ & RRA$\uparrow$ & RTA$\uparrow$ & AUC$\uparrow$ \\
\midrule
$\pi^3$ & 47.25 & 25.54 & 4.45 & 32.25 & 32.21 & 5.45 & 13.19 & 4.31 & 0.25 & 3.28 & 4.27 & 0.07 & 6.13 & 4.81 & 0.02 \\
$\pi^{3*}$ & 33.46 & 15.74 & 1.34 & 10.01 & 10.95 & 0.43 & \underline{99.89} & 11.31 & 4.20 & 3.25 & 4.41 & 0.10 & 2.13 & 3.32 & 0.03 \\
VGGT & 28.20 & 13.41 & 1.80 & 2.21 & 2.91 & 0.10 & 10.02 & 2.00 & 0.03 & 4.03 & 3.27 & 0.03 & 4.70 & 2.14 & 0.05 \\
Wid3R & \underline{85.50} & \underline{70.85} & \underline{37.27} & \underline{60.23} & \underline{62.01} & \underline{19.04} & 62.87 & \underline{43.39} & \underline{14.16} & \underline{45.60} & \underline{51.88} & \underline{17.41} & \underline{76.26} & \underline{75.65} & \underline{36.09} \\
\midrule
Ours & \textbf{95.94} & \textbf{88.31} & \textbf{59.60} & \textbf{77.01} & \textbf{73.13} & \textbf{41.73} & \textbf{100.00} & \textbf{98.39} & \textbf{85.34} & \textbf{97.72} & \textbf{97.18} & \textbf{65.61} & \textbf{82.92} & \textbf{82.21} & \textbf{49.19} \\
\bottomrule
\end{tabular*}
\endgroup
\end{table*}

\subsection{Experimental Setup}
\label{sec:setup}
\paragraph{Data and training.}
We train on Aria Synthetic Environments (ASE)~\cite{avetisyan2024scenescript}, ScanNet++~\cite{scannetpp}, and RealseeDB~\cite{li2026argus}; disjoint scene splits give four held-out test groups, and Stanford2D3D~\cite{stanford2d3d} is unseen. We train at $448\times224$ with $N\in[2,24]$ views per step and up to 64 frames per batch, using AdamW~\cite{loshchilov2019adamw} ($\beta=(0.9,0.95)$, weight decay 0.01), bfloat16, and a cosine schedule from $10^{-4}$ to $10^{-6}$; 64k steps take 5 days on one 96\,GB RTX PRO 6000 GPU (67.6\,GiB peak). Inference on 2--16 views takes 42--118\,ms and at most 4.24\,GiB.

\paragraph{Comparison and metrics.}
Baselines are evaluated as released, and $\pi^{3*}$ fully fine-tunes $\pi^3$ on our data for 64k steps. Wid3R takes GT camera-model tokens, whereas GRACE uses RGB only. All models run at native resolution on unordered, randomly sampled views; points are aligned to GT by $\mathrm{Sim}(3)$ with ICP~\cite{umeyama1991least,besl1992method}, and RRA and RTA threshold relative rotation and translation-direction errors at $5^\circ$, with AUC integrated up to it~\cite{vggt,jung2026wid3r}.

\subsection{Qualitative Comparison}
\label{sec:qualitative}
\begin{figure*}[!t]
    \centering
    \includegraphics[width=\textwidth]{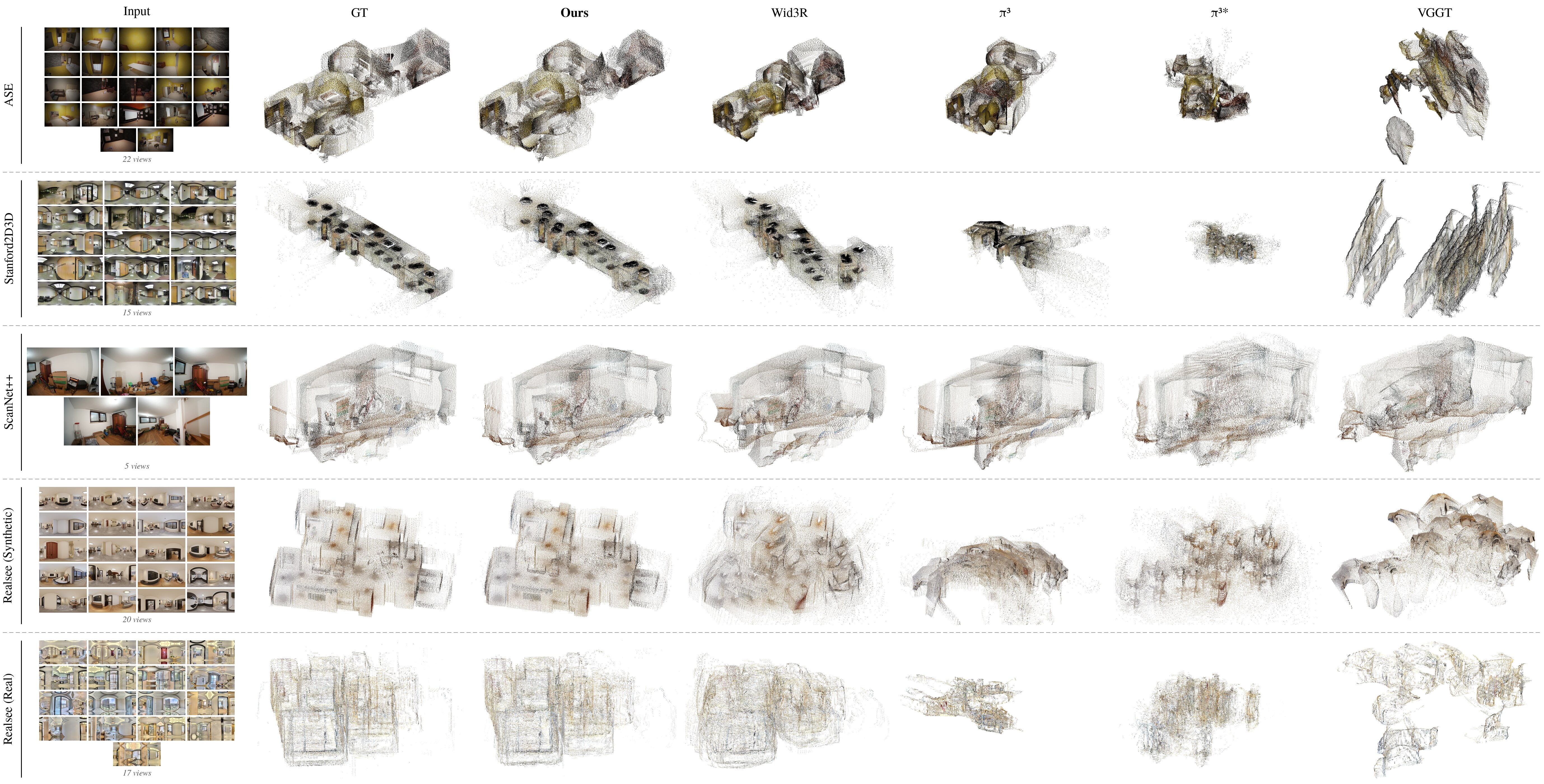}
    \caption{\textbf{Reconstruction examples.}
    One scene per group with view counts (random $N\in[2,24]$, as in training); columns show inputs, GT, Ours, Wid3R, $\pi^3$, $\pi^{3*}$, and VGGT. Stanford2D3D is unseen during training.}
    \label{fig:qualitative}
\end{figure*}

In \cref{fig:qualitative}, GRACE recovers complete multi-room layouts in every group, keeping walls and furniture consistent even across 20+ fisheye or ERP views. On the unseen Stanford2D3D, it reproduces the straight corridor with its regularly spaced fixtures, whereas Wid3R bends the corridor and overlaps rooms on both RealseeDB scenes. Both $\pi^3$ variants collapse fisheye and ERP scenes into compact clusters, and VGGT fractures them into disconnected planar fragments. Even on ScanNet++, where all methods recover the overall room, GRACE stays closest to the GT in wall placement and furniture layout.

\begin{table}[t]
\centering
\caption{\textbf{Perspective inputs.} Pinhole-only ScanNet++ scenes; a subset of the metrics in \cref{tab:baseline-recon,tab:baseline-depth,tab:baseline-pose}.}
\label{tab:pinhole}
\begingroup
\small
\setlength{\tabcolsep}{3pt}
\renewcommand{\arraystretch}{1.0}
\begin{tabular*}{\columnwidth}{@{\extracolsep{\fill}}lccccccc@{}}
\toprule
\textbf{Method}
& \textbf{Acc}$\downarrow$ & \textbf{NC}$\uparrow$ & \textbf{Abs}$\downarrow$ & \textbf{RMSE}$\downarrow$ & \textbf{RRA}$\uparrow$ & \textbf{RTA}$\uparrow$ & \textbf{AUC}$\uparrow$ \\
\midrule
$\pi^3$ & \underline{0.114} & \underline{0.795}  & \underline{0.104} & \underline{0.226} & \underline{72.08} & \underline{57.06} & \underline{14.69} \\
VGGT & 0.152 & 0.750 & 0.115 & 0.250 & 47.58 & 32.86 & 5.97 \\
Wid3R & 0.227 & 0.650 & 0.123 & 0.324 & 36.93 & 29.26 & 3.22 \\
\midrule
\textbf{Ours} & \textbf{0.066} & \textbf{0.834} & \textbf{0.088} & \textbf{0.178} & \textbf{87.79} & \textbf{69.05} & \textbf{30.74} \\
\bottomrule
\end{tabular*}
\endgroup
\end{table}

\begin{figure*}[t]
    \centering
    \includegraphics[width=\textwidth]{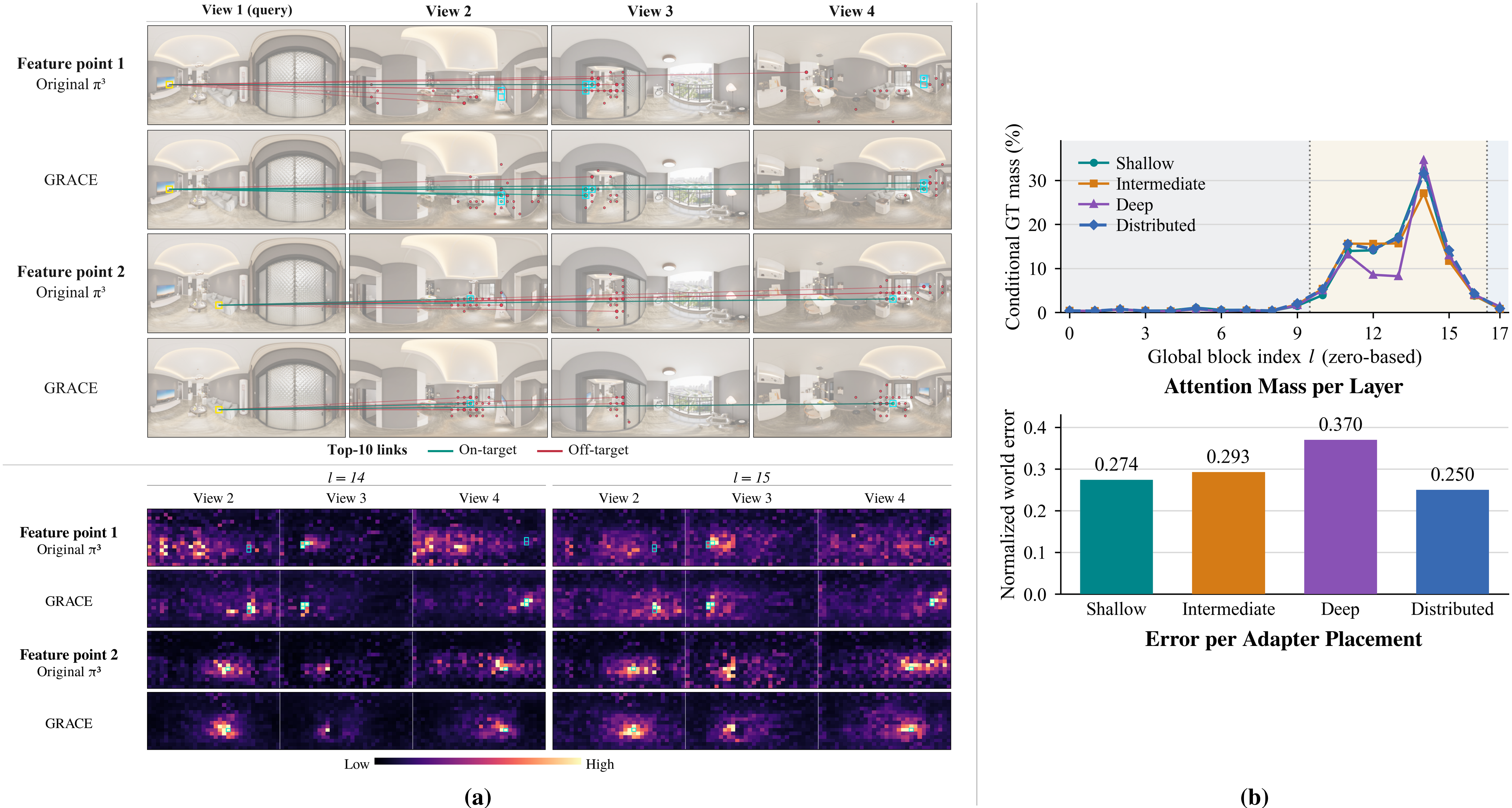}
    \caption{\textbf{Cross-view attention and adapter placement.} Geometrically supported patches contain a GT surface point within 5\,cm of the query's 3D point.
    (a) Top: $\pi^3$ and GRACE at $l=15$ for two queries; dots mark the top 50 attended patches, and lines link each query to its top 10, in green for supported patches and red otherwise. Bottom: native attention maps at $l=14$ and $l=15$ on a shared color scale; GRACE concentrates attention on regions observing the query's 3D point.
    (b) Top: share of native cross-view attention on supported patches per global block, with AVGGT stages shaded. Bottom: source-balanced normalized world error for each placement of five adapters.}
    \label{fig:attention}
\end{figure*}

\begin{table*}[t]
\centering
\begin{minipage}[t]{\columnwidth}
\centering
\caption{\textbf{RFE ray accuracy.} Mean patch-center angular error vs.\ ground truth on test scenes, and fractions within $1^\circ$ and $2^\circ$.}
\label{tab:rfe-ray-accuracy}
\begingroup
\small
\setlength{\tabcolsep}{3pt}
\renewcommand{\arraystretch}{1.0}
\begin{tabular*}{\linewidth}{@{\extracolsep{\fill}}lccc@{}}
\toprule
\textbf{Dataset} & \textbf{Error}$\downarrow$ & $\boldsymbol{\le 1^\circ}\uparrow$ & $\boldsymbol{\le 2^\circ}\uparrow$ \\
\midrule
ScanNet++         & $0.78^\circ$ & 78.83\% & 96.36\% \\
ASE               & $0.58^\circ$ & 90.37\% & 99.95\% \\
Realsee Synthetic & $1.54^\circ$ & 49.10\% & 78.11\% \\
Realsee Real      & $0.74^\circ$ & 81.05\% & 98.52\% \\
Stanford2D3D      & $1.56^\circ$ & 57.14\% & 79.26\% \\
\bottomrule
\end{tabular*}
\endgroup
\end{minipage}\hfill
\begin{minipage}[t]{\columnwidth}
\centering
\caption{\textbf{RRGA ablation.} Errors on the validation set: normalized World and Local point errors, rotation, and normalized translation.}
\label{tab:core}
\begingroup
\small
\setlength{\tabcolsep}{3pt}
\renewcommand{\arraystretch}{1.0}
\begin{tabular*}{\linewidth}{@{\extracolsep{\fill}}lcccc@{}}
\toprule
\textbf{Configuration}
& \textbf{World}$\downarrow$
& \textbf{Local}$\downarrow$
& \textbf{Rot.}$\downarrow$
& \textbf{Trans.}$\downarrow$ \\
\midrule
w/o RRGA
& 1.13 & 1.02 & 58.13 & 2.21 \\
LoRA
& 0.47 & 0.39 & 20.53 & 0.91 \\
2D RoPE
& 0.36 & 0.08 & 10.18 & 0.54 \\
\midrule
\textbf{Ours}
& \textbf{0.14}
& \textbf{0.05}
& \textbf{4.25}
& \textbf{0.22} \\
\bottomrule
\end{tabular*}
\endgroup
\end{minipage}
\end{table*}

\subsection{Quantitative Comparison}
\label{sec:main-results}
\paragraph{3D reconstruction.}
GRACE achieves the best Acc, Cmp, and NC in every group (\cref{tab:baseline-recon}), with the largest margins on the ERP scenes of RealseeDB, one of our training sources: against Wid3R, it more than halves Acc and Cmp on Realsee Real and cuts them by an order of magnitude on Realsee Syn. GRACE also leads on Wid3R's training domains (ScanNet++, ASE) and the unseen Stanford2D3D. Meanwhile, $\pi^{3*}$ improves Cmp over $\pi^3$ but not Acc consistently and remains far behind GRACE.

\paragraph{Depth.}
GRACE attains the lowest Abs and RMSE in every group (\cref{tab:baseline-depth}), reducing Abs by up to $56\%$ over Wid3R and lifting $\delta_1$ above $96\%$ on RealseeDB. On the unseen Stanford2D3D, Wid3R retains a marginally higher $\delta_1$, while GRACE still attains lower Abs and RMSE.

\paragraph{Camera pose.}
Pose shows the clearest gains (\cref{tab:baseline-pose}). GRACE leads every metric across all camera types, more than doubling Wid3R's AUC at $5^\circ$ on ASE and nearly quadrupling it on Realsee Real, whereas the baselines degrade sharply on panoramas and $\pi^{3*}$ lags far behind in RTA and AUC. On the unseen Stanford2D3D, GRACE also leads all three pose metrics, although its margin over Wid3R is smaller than on the training groups. On Realsee Synthetic, whose GT relative rotations are all zero, we compare methods by RTA and AUC rather than RRA, noting that AUC there is governed mainly by translation accuracy.

\subsection{Perspective Inputs}
\label{sec:perspective}
Adapting a pretrained model to wide-FoV projections risks degrading the original accuracy it was built for. We evaluate on a separate pinhole-only ScanNet++ test set (\cref{tab:pinhole}). GRACE improves on released $\pi^3$ across all reported reconstruction, depth, and pose metrics, with the largest gain in pose. In contrast, Wid3R, trained for wide-FoV inputs, falls below $\pi^3$ in both reconstruction and pose accuracy.

\subsection{Ablation and Analysis}
\label{sec:controls}
\label{sec:placement}
\label{sec:layerwise}
\paragraph{Ray accuracy.}
Without camera parameters, RFE reaches a mean angular error of $0.58^\circ$--$1.56^\circ$ across all test sets, (\cref{tab:rfe-ray-accuracy}). Errors stay below $1^\circ$ on ScanNet++, ASE, and Realsee Real, and even on Realsee Syn.\ and Stanford2D3D, over $78\%$ of patches lie within $2^\circ$. By \cref{eq:bound}, such errors perturb the rotary operator only proportionally, and on Realsee Syn., GRACE still attains its largest reconstruction margins (\cref{tab:baseline-recon}).

\paragraph{Adapter design.}
\Cref{tab:core} compares four variants that differ only in the adapter: w/o RRGA, LoRA~\cite{lora} (rank 86; GRACE's trainable-parameter count and LR), a parallel adapter with 2D RoPE, and GRACE. Removing RRGA increases world error $8\times$, and LoRA trails both parallel adapters, possibly because modifying native projections perturbs perspective priors, whereas parallel branches leave the native weights intact and add only a residual correction. The 2D RoPE adapter isolates this structural benefit: with grid positions alone, it already halves the rotation error of LoRA. Replacing part of the 2D RoPE channels with predicted rays then more than halves world, rotation, and translation errors, while Local error improves least.

\paragraph{Placement and attention.}
Consistent with AVGGT~\cite{avggt}, attention on geometrically supported patches stays low early and peaks at $l=14$ within the view-alignment stage (\cref{fig:attention}(b), top). A lightweight ablation with five adapters (\cref{fig:attention}(b), bottom) shows that distributing them across depth outperforms concentrating them in this stage, as early residuals feed into alignment and later ones refine it, whereas deep placement performs worst. The final model therefore distributes nine adapters at every other global block. In \cref{fig:attention}(a), earlier RRGA residuals already focus attention on the query's 3D point at $l=14$, a block without an adapter, indicating that they propagate through subsequent blocks.
\section{Conclusion}
\label{sec:conclusion}
Feed-forward 3D foundation models pretrained on perspective imagery degrade on wide-FoV inputs, in part because RoPE relates patches by grid offsets that no longer reflect ray directions. GRACE addresses this from RGB alone by inferring camera-local rays and injecting them through parallel adapters, correcting rather than replacing the pretrained aggregation. Across pinhole, fisheye, and ERP inputs, it outperforms the evaluated baselines on nearly every reconstruction, depth, and pose metric with ablations showing the benefit of ray conditioning over low-rank and 2D RoPE alternatives and of distributing adapters across depth.
\section*{LLM Usage Statement}
OpenAI's ChatGPT (GPT) was used to obtain reviewer-style feedback on the manuscript and to assist with writing and editing, including language refinement, grammatical corrections, and consistency checks of mathematical notation and technical terminology. It was also used to assist with refining related work and citations, code and implementation, and figures and visual materials. These uses were limited to assisting with author-produced content. No LLM or generative AI tools were used for experimental design, execution, or analysis, data synthesis or annotation, or the formulation of research ideas, hypotheses, claims, or conclusions. The authors independently reviewed and verified the AI-assisted content and take full responsibility for all submitted material.

{
    \small
    \bibliographystyle{ieeenat_fullname}
    \bibliography{main}

@String(CVPR= {IEEE Conf. Comput. Vis. Pattern Recog.})

@String(ICCV= {Int. Conf. Comput. Vis.})

@String(ECCV= {Eur. Conf. Comput. Vis.})

@String(ICLR = {Int. Conf. Learn. Represent.})

@String(CVPR  = {CVPR})

@String(ICCV  = {ICCV})

@String(ECCV  = {ECCV})

@String(ICLR  = {ICLR})

@InProceedings{dust3r,
    author    = {Wang, Shuzhe and Leroy, Vincent and Cabon, Yohann and Chidlovskii, Boris and Revaud, Jerome},
    title={{DUSt3R: Geometric {3D} Vision Made Easy}},
    booktitle = {Proceedings of the IEEE/CVF Conference on Computer Vision and Pattern Recognition (CVPR)},
    month     = {June},
    year      = {2024},
    pages     = {20697-20709}
}

@inproceedings{mast3r,
      title={{Grounding Image Matching in 3D with MASt3R}}, 
      author={Vincent Leroy and Yohann Cabon and Jérôme Revaud},
      year={2024},
      eprint={2406.09756},
      archivePrefix={arXiv},
      primaryClass={cs.CV},
      url={https://arxiv.org/abs/2406.09756}, 

 booktitle={European Conference on Computer Vision},
}

@InProceedings{vggt,
    author    = {Wang, Jianyuan and Chen, Minghao and Karaev, Nikita and Vedaldi, Andrea and Rupprecht, Christian and Novotny, David},
    title={{VGGT: Visual Geometry Grounded Transformer}},
    booktitle = {Proceedings of the IEEE/CVF Conference on Computer Vision and Pattern Recognition (CVPR)},
    month     = {June},
    year      = {2025},
    pages     = {5294-5306}
}

@inproceedings{pi3,
      title={{$\pi^3$: Permutation-Equivariant Visual Geometry Learning}}, 
      author={Yifan Wang and Jianjun Zhou and Haoyi Zhu and Wenzheng Chang and Yang Zhou and Zizun Li and Junyi Chen and Jiangmiao Pang and Chunhua Shen and Tong He},
      year={2026},
      eprint={2507.13347},
      archivePrefix={arXiv},
      primaryClass={cs.CV},
      url={https://arxiv.org/abs/2507.13347}, 

 booktitle={International Conference on Learning Representations},
}

@inproceedings{mapanything,
      title={{MapAnything: Universal Feed-Forward Metric 3D Reconstruction}}, 
      author={Nikhil Keetha and Norman Müller and Johannes Schönberger and Lorenzo Porzi and Yuchen Zhang and Tobias Fischer and Arno Knapitsch and Duncan Zauss and Ethan Weber and Nelson Antunes and Jonathon Luiten and Manuel Lopez-Antequera and Samuel Rota Bulò and Christian Richardt and Deva Ramanan and Sebastian Scherer and Peter Kontschieder},
      year={2026},
      eprint={2509.13414},
      archivePrefix={arXiv},
      primaryClass={cs.CV},
      url={https://arxiv.org/abs/2509.13414}, 

 booktitle={International Conference on 3D Vision},
}

@InProceedings{unik3d,
    author    = {Piccinelli, Luigi and Sakaridis, Christos and Segu, Mattia and Yang, Yung-Hsu and Li, Siyuan and Abbeloos, Wim and Van Gool, Luc},
    title={{UniK3D: Universal Camera Monocular 3D Estimation}},
    booktitle = {Proceedings of the IEEE/CVF Conference on Computer Vision and Pattern Recognition (CVPR)},
    month     = {June},
    year      = {2025},
    pages     = {1028-1039}
}

@inproceedings{jung2026wid3r,
  title={Wid3R: Wide field-of-view 3D reconstruction via camera model conditioning},
  author={Jung, Dongki and Choi, Jaehoon and Qureshi, Adil and Jeong, Somi and Manocha, Dinesh and Yeon, Suyong},
  booktitle={European Conference on Computer Vision},
  pages={665--684},
  year={2026},
  organization={Springer}
}

@inproceedings{guruprasad2026cam3r,
  title={CAM3R: Camera-agnostic model for 3D reconstruction},
  author={Guruprasad, Namitha and Yadav, Abhay and Chellappa, Rama and Peng, Cheng},
  booktitle={European Conference on Computer Vision},
  pages={247--264},
  year={2026},
  organization={Springer}
}

@inproceedings{fisheye3r,
      title={{Fisheye3R: Adapting Unified 3D Feed-Forward Foundation Models to Fisheye Lenses}}, 
      author={Ruxiao Duan and Erin Hong and Dongxu Zhao and Eric Turner and Alex Wong and Yunwen Zhou},
      year={2026},
      eprint={2603.28896},
      archivePrefix={arXiv},
      primaryClass={cs.CV},
      url={https://arxiv.org/abs/2603.28896}, 

 booktitle={European Conference on Computer Vision},
}

@inproceedings{panovggt,
  author    = {Guo, Yijing and Chao, Mengjun and Wang, Luo and Zhao, Tianyang and Dai, Haizhao and Zhang, Yingliang and Yu, Jingyi and Shi, Yujiao},
  title     = {{PanoVGGT}: Feed-Forward {3D} Reconstruction from Panoramic Imagery},
  booktitle = {Proceedings of the IEEE/CVF Conference on Computer Vision and Pattern Recognition (CVPR)},
  year      = {2026},
  pages     = {36444--36453},
  eprint    = {2603.17571},
  archivePrefix = {arXiv},
  url       = {https://openaccess.thecvf.com/content/CVPR2026/html/Guo_PanoVGGT_Feed-Forward_3D_Reconstruction_from_Panoramic_Imagery_CVPR_2026_paper.html}
}

@inproceedings{li2026argus,
  title={Argus: Metric panoramic {3D} reconstruction for indoor scenes},
  author={Li, Xi and Li, Linyuan and Wu, Yan and Rao, Tong and Zhang, Kai and Hui, Xinchen and Pan, Cihui},
  booktitle={European Conference on Computer Vision},
  pages={628--647},
  year={2026},
  organization={Springer}
}

@InProceedings{Yuan_2026_CVPR,
    author    = {Yuan, Jiayi and Jiang, Haobo and Soh, De Wen and Zhao, Na},
    title     = {VGGT-360: Geometry-Consistent Zero-Shot Panoramic Depth Estimation},
    booktitle = {Proceedings of the IEEE/CVF Conference on Computer Vision and Pattern Recognition (CVPR)},
    month     = {June},
    year      = {2026},
    pages     = {19874-19883}
}

@inproceedings{prope,
      title={{Cameras as Relative Positional Encoding}}, 
      author={Ruilong Li and Brent Yi and Junchen Liu and Hang Gao and Yi Ma and Angjoo Kanazawa},
      year={2025},
      eprint={2507.10496},
      archivePrefix={arXiv},
      primaryClass={cs.CV},
      url={https://arxiv.org/abs/2507.10496}, 

 booktitle={Advances in Neural Information Processing Systems},
}

@inproceedings{wu2026rayrope,
  title={Rayrope: Projective ray positional encoding for multi-view attention},
  author={Wu, Yu and Jeon, Minsik and Chang, Jen-Hao Rick and Tuzel, Oncel and Tulsiani, Shubham},
  booktitle={European Conference on Computer Vision},
  pages={192--210},
  year={2026},
  organization={Springer}
}

@InProceedings{ucpe,
    author    = {Zhang, Cheng and Li, Boying and Wei, Meng and Cao, Yan-Pei and Gambardella, Camilo and Phung, Dinh and Cai, Jianfei},
    title={{Unified Camera Positional Encoding for Controlled Video Generation}},
    booktitle = {Proceedings of the IEEE/CVF Conference on Computer Vision and Pattern Recognition (CVPR)},
    month     = {June},
    year      = {2026},
    pages     = {38027-38037}
}

@article{gray,
      title={{G-ray: Ray-Level Relative Geometric Position Encoding in Multi-View Vision Transformers under Camera Heterogeneity}}, 
      author={Shuo Zhang and Xin Su and Wei Wang and Jun Liu and Xinrui Zeng and Yongsen Chen and Chenjie Wang and Guibo Zhu and Jinqiao Wang and Bin Luo and Liangpei Zhang},
      year={2026},
      eprint={2609.15018},
      archivePrefix={arXiv},
      primaryClass={cs.CV},
      url={https://arxiv.org/abs/2609.15018}, 

 journal={arXiv preprint arXiv:2609.15018},
}

@article{spherope,
      title={{SpheRoPE: Zero-Shot Optimization-Free 360 Panorama Generation with Spherical RoPE}}, 
      author={Or Hirschorn and Aaron Olender and Eli Alshan and Ianir Ideses and Lior Fritz and Sagie Benaim},
      year={2026},
      eprint={2606.32033},
      archivePrefix={arXiv},
      primaryClass={cs.CV},
      url={https://arxiv.org/abs/2606.32033}, 

 journal={arXiv preprint arXiv:2606.32033},
}

@article{roformer,
 author={Jianlin Su and Murtadha Ahmed and Yu Lu and Shengfeng Pan and Wen Bo and Yunfeng Liu},
 title={{{RoFormer}: Enhanced Transformer with Rotary Position Embedding}},
 journal={Neurocomputing},
 volume={568}, pages={127063},
 year={2024}, doi={10.1016/j.neucom.2023.127063}
}

@inproceedings{lora,
      title={{LoRA: Low-Rank Adaptation of Large Language Models}}, 
      author={Edward J. Hu and Yelong Shen and Phillip Wallis and Zeyuan Allen-Zhu and Yuanzhi Li and Shean Wang and Lu Wang and Weizhu Chen},
      year={2022},
      eprint={2106.09685},
      archivePrefix={arXiv},
      primaryClass={cs.CL},
      url={https://arxiv.org/abs/2106.09685}, 

 booktitle={International Conference on Learning Representations},
}

@article{dinov2,
      title={{DINOv2: Learning Robust Visual Features without Supervision}}, 
      author={Maxime Oquab and Timothée Darcet and Théo Moutakanni and Huy Vo and Marc Szafraniec and Vasil Khalidov and Pierre Fernandez and Daniel Haziza and Francisco Massa and Alaaeldin El-Nouby and Mahmoud Assran and Nicolas Ballas and Wojciech Galuba and Russell Howes and Po-Yao Huang and Shang-Wen Li and Ishan Misra and Michael Rabbat and Vasu Sharma and Gabriel Synnaeve and Hu Xu and Hervé Jegou and Julien Mairal and Patrick Labatut and Armand Joulin and Piotr Bojanowski},
      year={2024},
      eprint={2304.07193},
      archivePrefix={arXiv},
      primaryClass={cs.CV},
      url={https://arxiv.org/abs/2304.07193}, 

 journal={Transactions on Machine Learning Research},
}

@article{stanford2d3d,
      title={{Joint 2D-3D-Semantic Data for Indoor Scene Understanding}}, 
      author={Iro Armeni and Sasha Sax and Amir R. Zamir and Silvio Savarese},
      year={2017},
      eprint={1702.01105},
      archivePrefix={arXiv},
      primaryClass={cs.CV},
      url={https://arxiv.org/abs/1702.01105}, 

 journal={arXiv preprint arXiv:1702.01105},
}

@InProceedings{scannetpp,
    author    = {Yeshwanth, Chandan and Liu, Yueh-Cheng and Nie{\ss}ner, Matthias and Dai, Angela},
    title={{ScanNet++: A High-Fidelity Dataset of 3D Indoor Scenes}},
    booktitle = {Proceedings of the IEEE/CVF International Conference on Computer Vision (ICCV)},
    month     = {October},
    year      = {2023},
    pages     = {12-22}
}

@InProceedings{avggt,
 author={Sun, Xianbing and Zhu, Zhikai and Lou, Zhengyu and Yang, Bo and Tang, Jinyang and Zhang, Liqing and Wang, He and Zhang, Jianfu},
 title={{AVGGT: Rethinking Global Attention for Accelerating VGGT}},
 booktitle={Proceedings of the IEEE/CVF Conference on Computer Vision and Pattern Recognition (CVPR)},
 year={2026}, pages={251--260},
 url={https://openaccess.thecvf.com/content/CVPR2026/html/Sun_AVGGT_Rethinking_Global_Attention_for_Accelerating_VGGT_CVPR_2026_paper.html}
}

@inproceedings{miyato2024gta,
  title={{GTA}: A geometry-aware attention mechanism for multi-view transformers},
  author={Miyato, Takeru and Jaeger, Bernhard and Welling, Max and Geiger, Andreas},
  booktitle={International Conference on Learning Representations},
  year={2024}
}

@inproceedings{avetisyan2024scenescript,
  title={{SceneScript}: Reconstructing scenes with an autoregressive structured language model},
  author={Avetisyan, Armen and Xie, Christopher and Howard-Jenkins, Henry and Yang, Tsun-Yi and Aroudj, Samir and Patra, Suvam and Zhang, Fuyang and Frost, Duncan and Holland, Luke and Orme, Campbell and others},
  booktitle={European Conference on Computer Vision},
  pages={247--263},
  year={2024},
  organization={Springer}
}

@inproceedings{sun2021neuralrecon,
  author    = {Sun, Jiaming and Xie, Yiming and Chen, Linghao and Zhou, Xiaowei and Bao, Hujun},
  title     = {{NeuralRecon}: Real-Time Coherent {3D} Reconstruction From Monocular Video},
  booktitle = {Proceedings of the IEEE/CVF Conference on Computer Vision and Pattern Recognition (CVPR)},
  year      = {2021},
  pages     = {15598--15607},
  url       = {https://openaccess.thecvf.com/content/CVPR2021/html/Sun_NeuralRecon_Real-Time_Coherent_3D_Reconstruction_From_Monocular_Video_CVPR_2021_paper.html}
}

@article{campos2021orbslam3,
  author  = {Campos, Carlos and Elvira, Richard and {G{\'o}mez Rodr{\'i}guez}, Juan J. and Montiel, Jos{\'e} M. M. and Tardos, Juan D.},
  title   = {{ORB-SLAM3}: An Accurate Open-Source Library for Visual, Visual-Inertial, and Multimap {SLAM}},
  journal = {IEEE Transactions on Robotics},
  volume  = {37},
  number  = {6},
  pages   = {1874--1890},
  year    = {2021},
  doi     = {10.1109/TRO.2021.3075644},
  url     = {https://doi.org/10.1109/TRO.2021.3075644}
}

@inproceedings{yogamani2019woodscape,
  author    = {Yogamani, Senthil and Hughes, Ciaran and Horgan, Jonathan and Sistu, Ganesh and Varley, Padraig and O'Dea, Derek and Uricar, Michal and Milz, Stefan and Simon, Martin and Amende, Karl and Witt, Christian and Rashed, Hazem and Chennupati, Sumanth and Nayak, Sanjaya and Mansoor, Saquib and Perrotton, Xavier and Perez, Patrick},
  title     = {{WoodScape}: A Multi-Task, Multi-Camera Fisheye Dataset for Autonomous Driving},
  booktitle = {Proceedings of the IEEE/CVF International Conference on Computer Vision (ICCV)},
  pages     = {9308--9318},
  year      = {2019},
  doi       = {10.1109/ICCV.2019.00940},
  url       = {https://openaccess.thecvf.com/content_ICCV_2019/html/Yogamani_WoodScape_A_Multi-Task_Multi-Camera_Fisheye_Dataset_for_Autonomous_Driving_ICCV_2019_paper.html}
}

@inproceedings{zhang2025pansplat,
  author    = {Zhang, Cheng and Xu, Haofei and Wu, Qianyi and Gambardella, Camilo Cruz and Phung, Dinh and Cai, Jianfei},
  title     = {{PanSplat}: {4K} Panorama Synthesis with Feed-Forward Gaussian Splatting},
  booktitle = {Proceedings of the IEEE/CVF Conference on Computer Vision and Pattern Recognition (CVPR)},
  year      = {2025},
  pages     = {11437--11447},
  doi       = {10.1109/CVPR52734.2025.01068},
  url       = {https://openaccess.thecvf.com/content/CVPR2025/html/Zhang_PanSplat_4K_Panorama_Synthesis_with_Feed-Forward_Gaussian_Splatting_CVPR_2025_paper.html}
}

@inproceedings{tiradogarin2025anycalib,
  author    = {Tirado-Gar{\'\i}n, Javier and Civera, Javier},
  title     = {{AnyCalib}: On-Manifold Learning for Model-Agnostic Single-View Camera Calibration},
  booktitle = {Proceedings of the IEEE/CVF International Conference on Computer Vision (ICCV)},
  pages     = {8044--8055},
  year      = {2025},
  doi       = {10.1109/ICCV51701.2025.00754},
  url       = {https://openaccess.thecvf.com/content/ICCV2025/html/Tirado-Garin_AnyCalib_On-Manifold_Learning_for_Model-Agnostic_Single-View_Camera_Calibration_ICCV_2025_paper.html}
}

@inproceedings{shen2026fastvggt,
  title     = {{FastVGGT}: Fast Visual Geometry Transformer},
  author    = {Shen, You and Zhang, Zhipeng and Qu, Yansong and Zheng, Xiawu and Ji, Jiayi and Zhang, Shengchuan and Cao, Liujuan},
  booktitle = {International Conference on Learning Representations (ICLR)},
  year      = {2026},
  url       = {https://proceedings.iclr.cc/paper_files/paper/2026/hash/9f5b159f2c1d216d73bc0c289763dbfc-Abstract-Conference.html}
}

@inproceedings{wang2026httm,
  title     = {{HTTM}: Head-wise Temporal Token Merging for Faster {VGGT}},
  author    = {Wang, Weitian and Meiner, Lukas and Shubham, Rai and {De La Parra}, Cecilia and Kumar, Akash},
  booktitle = {Proceedings of the IEEE/CVF Conference on Computer Vision and Pattern Recognition (CVPR)},
  pages     = {26379--26388},
  year      = {2026},
  url       = {https://openaccess.thecvf.com/content/CVPR2026/html/Wang_HTTM_Head-wise_Temporal_Token_Merging_for_Faster_VGGT_CVPR_2026_paper.html}
}

@inproceedings{elflein2026vggt3,
  title     = {{VGG-T}$^{3}$: Offline Feed-Forward {3D} Reconstruction at Scale},
  author    = {Elflein, Sven and Li, Ruilong and Agostinho, S{\'e}rgio and Gojcic, Zan and {Leal-Taix{\'e}}, Laura and Zhou, Qunjie and Osep, Aljosa},
  booktitle = {Proceedings of the IEEE/CVF Conference on Computer Vision and Pattern Recognition (CVPR)},
  pages     = {36464--36474},
  year      = {2026},
  url       = {https://openaccess.thecvf.com/content/CVPR2026/html/Elflein_VGG-T3_Offline_Feed-Forward_3D_Reconstruction_at_Scale_CVPR_2026_paper.html}
}

@inproceedings{must3r,
  author    = {Cabon, Yohann and Stoffl, Lucas and Antsfeld, Leonid and Csurka, Gabriela and Chidlovskii, Boris and Revaud, Jerome and Leroy, Vincent},
  title     = {{MUSt3R}: Multi-view Network for Stereo {3D} Reconstruction},
  booktitle = {Proceedings of the IEEE/CVF Conference on Computer Vision and Pattern Recognition (CVPR)},
  pages     = {1050--1060},
  year      = {2025},
  doi       = {10.1109/CVPR52734.2025.00106},
  url       = {https://openaccess.thecvf.com/content/CVPR2025/html/Cabon_MUSt3R_Multi-view_Network_for_Stereo_3D_Reconstruction_CVPR_2025_paper.html}
}

@inproceedings{vggtomega,
  author    = {Wang, Jianyuan and Chen, Minghao and Zhang, Shangzhan and Karaev, Nikita and Sch{\"o}nberger, Johannes and Labatut, Patrick and Bojanowski, Piotr and Novotny, David and Vedaldi, Andrea and Rupprecht, Christian},
  title     = {{VGGT-$\Omega$}},
  booktitle = {Proceedings of the IEEE/CVF Conference on Computer Vision and Pattern Recognition (CVPR)},
  pages     = {21486--21499},
  year      = {2026},
  url       = {https://openaccess.thecvf.com/content/CVPR2026/html/Wang_VGGT-ohm_CVPR_2026_paper.html}
}

@inproceedings{guo2025dac,
  author    = {Guo, Yuliang and Garg, Sparsh and Miangoleh, S. Mahdi H. and Huang, Xinyu and Ren, Liu},
  title     = {Depth Any Camera: Zero-Shot Metric Depth Estimation from Any Camera},
  booktitle = {Proceedings of the IEEE/CVF Conference on Computer Vision and Pattern Recognition (CVPR)},
  pages     = {26996--27006},
  year      = {2025},
  doi       = {10.1109/CVPR52734.2025.02514},
  url       = {https://openaccess.thecvf.com/content/CVPR2025/html/Guo_Depth_Any_Camera_Zero-Shot_Metric_Depth_Estimation_from_Any_Camera_CVPR_2025_paper.html}
}

@inproceedings{ye2026omnipoint,
  author    = {Ye, Botao and Pollefeys, Marc and Yang, Ming-Hsuan and Kundu, Abhijit},
  title     = {{OmniPoint}: Universal Monocular Metric Pointcloud from Any Camera},
  booktitle = {Computer Vision -- ECCV 2026},
  pages     = {564--582},
  year      = {2026},
  url       = {https://arxiv.org/abs/2609.09394}
}

@inproceedings{gangopadhyay2026dex,
  author    = {Gangopadhyay, Rit and Wong, Alex},
  title     = {From Perspective to Fisheye Depth Estimation and Open-Vocabulary Segmentation},
  booktitle = {Computer Vision -- ECCV 2026},
  pages     = {245--265},
  year      = {2026},
  doi       = {10.1007/978-3-032-37627-5_14},
  url       = {https://doi.org/10.1007/978-3-032-37627-5_14}
}

@article{huber1964robust,
  author  = {Huber, Peter J.},
  title   = {Robust Estimation of a Location Parameter},
  journal = {The Annals of Mathematical Statistics},
  year    = {1964},
  volume  = {35},
  number  = {1},
  pages   = {73--101},
  doi     = {10.1214/aoms/1177703732},
  url     = {https://doi.org/10.1214/aoms/1177703732}
}

@inproceedings{wang2025cut3r,
  author    = {Wang, Qianqian and Zhang, Yifei and
               Holynski, Aleksander and Efros, Alexei A. and
               Kanazawa, Angjoo},
  title     = {Continuous {3D} Perception Model with
               Persistent State},
  booktitle = {Proceedings of the IEEE/CVF Conference
               on Computer Vision and Pattern
               Recognition (CVPR)},
  pages     = {10510--10522},
  year      = {2025},
  doi       = {10.1109/CVPR52734.2025.00983},
  url       = {https://openaccess.thecvf.com/content/CVPR2025/html/Wang_Continuous_3D_Perception_Model_with_Persistent_State_CVPR_2025_paper.html}
}

@inproceedings{zhang2025semantic,
  author    = {Zhang, Yesheng and Zhao, Xu},
  title     = {Semantic-guided Camera Ray Regression
               for Visual Localization},
  booktitle = {Proceedings of the IEEE/CVF International
               Conference on Computer Vision (ICCV)},
  pages     = {25639--25648},
  year      = {2025},
  url       = {https://openaccess.thecvf.com/content/ICCV2025/html/Zhang_Semantic-guided_Camera_Ray_Regression_for_Visual_Localization_ICCV_2025_paper.html}
}

@article{zhou2026xlens,
  title         = {{X-Lens}: Real-Time Metric Depth Estimation with Heterogeneous Cameras},
  author        = {Zhou, Heng and Liu, Shuhong and He, Yonghao and
                   Zhang, Bohao and Fu, Fa and Hou, Chenhui and
                   Hou, Xianbao and Han, Lijun and Sui, Wei},
  journal       = {arXiv preprint arXiv:2607.12993},
  year          = {2026},
  eprint        = {2607.12993},
  archivePrefix = {arXiv},
  url           = {https://arxiv.org/abs/2607.12993}
}

@inproceedings{zhang2024raydiffusion,
  author    = {Zhang, Jason Y. and Lin, Amy and
               Kumar, Moneish and Yang, Tzu-Hsuan and
               Ramanan, Deva and Tulsiani, Shubham},
  title     = {Cameras as Rays: Pose Estimation via
               Ray Diffusion},
  booktitle = {International Conference on Learning
               Representations (ICLR)},
  year      = {2024},
  url       = {https://proceedings.iclr.cc/paper_files/paper/2024/hash/66175cc3d241c1702521dd836cd08585-Abstract-Conference.html}
}

@inproceedings{zhang2023controlnet,
  author    = {Zhang, Lvmin and Rao, Anyi and
               Agrawala, Maneesh},
  title     = {Adding Conditional Control to
               Text-to-Image Diffusion Models},
  booktitle = {Proceedings of the IEEE/CVF International
               Conference on Computer Vision (ICCV)},
  pages     = {3836--3847},
  year      = {2023},
  doi       = {10.1109/ICCV51070.2023.00355},
  url       = {https://openaccess.thecvf.com/content/ICCV2023/html/Zhang_Adding_Conditional_Control_to_Text-to-Image_Diffusion_Models_ICCV_2023_paper.html}
}

@article{umeyama1991least,
  author  = {Umeyama, Shinji},
  title   = {Least-Squares Estimation of Transformation
             Parameters Between Two Point Patterns},
  journal = {IEEE Transactions on Pattern Analysis
             and Machine Intelligence},
  volume  = {13},
  number  = {4},
  pages   = {376--380},
  year    = {1991},
  doi     = {10.1109/34.88573},
  url     = {https://doi.org/10.1109/34.88573}
}

@article{besl1992method,
  author  = {Besl, Paul J. and McKay, Neil D.},
  title   = {A Method for Registration of {3-D} Shapes},
  journal = {IEEE Transactions on Pattern Analysis
             and Machine Intelligence},
  volume  = {14},
  number  = {2},
  pages   = {239--256},
  year    = {1992},
  doi     = {10.1109/34.121791},
  url     = {https://doi.org/10.1109/34.121791}
}

@inproceedings{loshchilov2019adamw,
  author    = {Loshchilov, Ilya and Hutter, Frank},
  title     = {Decoupled Weight Decay Regularization},
  booktitle = {International Conference on Learning
               Representations (ICLR)},
  year      = {2019},
  url       = {https://openreview.net/forum?id=Bkg6RiCqY7}
}
}


\end{document}